\documentclass[11pt]{article}
\usepackage[letterpaper,margin=1in]{geometry}
\usepackage{amsmath,amssymb,amsthm}
\usepackage[numbers,sort&compress]{natbib}
\usepackage[hidelinks]{hyperref}

\newtheorem{theorem}{Theorem}[section]
\newtheorem{proposition}[theorem]{Proposition}
\newtheorem{lemma}[theorem]{Lemma}
\numberwithin{equation}{section}
\numberwithin{table}{section}

\title{When can entmax be sampled by additive score noise?}
\author{%
  Sehej Jain\textsuperscript{1,*}\quad
  Agastya Seth\textsuperscript{1}\quad
  Yash Tomar\textsuperscript{2}\\[0.5em]
  \small\textsuperscript{1}Independent Researcher, San Jose, California, United States\\
  \small\textsuperscript{2}Independent Researcher, Easton, Maryland, United States\\
  \small\textsuperscript{*}Corresponding author,
  \href{mailto:sehej.jain@rutgers.edu}{\nolinkurl{sehej.jain@rutgers.edu}}}
\date{}
\hypersetup{pdftitle={When can entmax be sampled by additive score noise?},
            pdfauthor={Sehej Jain, Agastya Seth, and Yash Tomar}}

\newcommand{\pos}[1]{\left[#1\right]_+}
\newcommand{\R}{\mathbb{R}}
\newcommand{\E}{\mathbb{E}}
\newcommand{\dd}{\mathrm{d}}

\begin{document}
\maketitle

\begin{abstract}
Softmax probabilities are the law of an argmax after independent Gumbel
perturbations. We ask when sparse entmax probabilities can be sampled by an
argmax using one score-independent joint noise law, allowing dependence and
singularity. Sparsemax admits such a law through three alternatives, and
$1.5$-entmax through four. More generally, for residual power $r\geq 1$,
every entmax map with at most three alternatives has a representation, and
none with $\lfloor r\rfloor+3$ or more does. The four-alternative proof
establishes nonnegative probability increments across changes of active
support. The obstruction comes from a finite box at support entry and gives
a strictly positive uniform error for any fixed additive law. For sparsemax
we give a sampler on the edges of a simplex, rule out independent
identically distributed noise in the binary case and pairwise independence
in the ternary case, and exhibit a four-choice uniform error lower bound
of $1/64$ for one choice probability.
\end{abstract}

\begin{quote}

\end{quote}

\section{Introduction}\label{sec:intro}
A categorical prediction layer turns scores into probabilities, while a
perturb-and-argmax layer turns a random score vector into a single choice.
For softmax, independent standard Gumbel shocks make these two operations
agree in law \cite{yellott1977,maddison2014}. The same realization of the shocks can
then be used to evaluate a hard choice at several score vectors. Sparsemax
and $\alpha$-entmax with $1<\alpha\leq2$ are regularized prediction maps with
exact zeros \cite{martins2016,peters2019,blondel2020}. We write
$\alpha=1+1/r$, so that $r\geq1$ is the power in the closed form
\eqref{eq:threshold}, sparsemax is $r=1$, and $1.5$-entmax is $r=2$. We ask
whether these maps likewise
give the choice probabilities of one random score perturbation law for
\emph{every} input. If this fails, changing the dependence structure of the
shocks cannot fix the mismatch.

The question is an inverse one for additive random utility. The forward
correspondence from additive random utility to regularization is
classical \cite{hofbauer2002,feng2017}. We use the outside-option
cumulative distribution function (CDF) and surplus reconstruction route
of Armstrong and Vickers
\cite{armstrong2015}. We identify their restricted-price quadratic
example and an earlier circular-city construction with the
three-way sparsemax law in Subsection~\ref{sec:geometry}. Singularity matters
for piecewise-linear choice \cite{jaffe2010,armstrong2015}.
The three-alternative quadratic analysis of Feng, Li and Wang
\cite[Section~5]{feng2015} establishes substitution properties. The
CDF condition additionally controls rectangular differences.

Rodrigues \cite[Sections~2.3 and 3.2, Proposition~4]{rodrigues2026}
uses mixtures of consumer types to realize a prescribed price-response
matrix in the unconstrained region. The aggregate corner corrections come
from the individual types' constraints. The sparsemax slope on its
all-active region is compatible with that construction. Our comparison
fixes the entire sparsemax map, including its support transitions, and
tests for one score-independent joint law.

Hofbauer and Sandholm \cite[Proposition~2.2]{hofbauer2002} rule
out an additive representation for the logarithmic barrier with four
or more alternatives. Kim and Tewari
\cite[Sections~4.1--4.2, Theorem~8]{kim2019} obtain a four-or-more-arm
obstruction for the Tsallis bandit map with entropy exponent in $(0,1)$.
Both penalties give full support at finite scores. For
$\alpha=1+1/r\in(1,2]$, choices can enter or leave the support at finite
scores.
We prove a sharp boundary for the nonlinear $1.5$-entmax map,
with existence at four alternatives and impossibility at five. For the general sparse family the order of a
negative rectangular contrast depends on $r$.

Sparse Tsallis choice has also been studied as a perturbed-utility model
for consideration sets \cite{watanabe2025,lin2026}. In this usage the
perturbation is a regularizer on the probabilities. Distributionally
optimistic models can obtain sparse or Tsallis regularization by taking a
supremum over couplings for each score vector \cite[Examples
3.9--3.10]{taskesen2023}. In differentiable optimization, one can instead
choose a noise law and smooth the optimizer by averaging, or retain
perturbations and relax the hard optimization problem
\cite{berthet2020,paulus2020}. Our results concern a prescribed
probability map and a single, fixed law for the hard argmax.

\section{Setting and results}\label{sec:setting}
Let $r\geq 1$ be finite, let $N$ be the number of alternatives, and index
them by $0,\ldots,N-1$. Write $\Delta_N$ for the probability simplex.
Use the normalized scores $u=(\alpha-1)\ell$ for conventional logits
$\ell$ and $\alpha=1+1/r$. The regularized surplus is
\begin{equation}\label{eq:surplus}
V_r(u)=\max_{p\in\Delta_N}
 \left\{u^\top p-\frac{1}{1+1/r}\sum_{i=0}^{N-1}p_i^{1+1/r}\right\}.
\end{equation}
Strict convexity of the penalty gives a unique maximizer $p(u)$.
The optimality conditions give
\begin{equation}\label{eq:threshold}
p_i(u)=\pos{u_i-t}^r,\qquad
\sum_i\pos{u_i-t}^r=1.
\end{equation}
The threshold $t$ is unique and is monotone in each score. Adding a
constant to every score adds it to $t$. These two facts give
$|t(u)-t(u')|\leq\|u-u'\|_\infty$. In particular $p$ is continuous.
Also $\max_i u_i-1\leq t<\max_i u_i$, since every positive residual
is at most one.

An additive representation uses a finite random vector
$\varepsilon\in\R^N$ whose law is independent of $u$. It chooses an
index maximizing $u_i+\varepsilon_i$. In conventional logit units
the noise is $r\varepsilon$. We allow any tie selection
supported on the maximizing indices, including selections depending on
$u$. Let $Q_i(u)$ denote the probability of selecting index $i$.

\begin{theorem}\label{thm:main}
For every finite $r\geq 1$ and $N\leq 3$, there is an additive
representation of $p$. There is also one for $r=2$ and $N=4$.
For $N\geq\lfloor r\rfloor+3$, there is a constant $c_r>0$ such that
every fixed additive law and tie rule satisfies
\begin{equation}\label{eq:uniformgap}
  \sup_{u\in\R^N}|Q_0(u)-p_0(u)|\geq c_r .
\end{equation}
For sparsemax one may take $c_1=1/64$, and for $1.5$-entmax
$c_2=5.2\cdot10^{-4}$. The maximal feasible $N$ is
therefore three for $1\leq r<2$ and four for $r=2$.
For $r>2$ the status of $4\leq N\leq\lfloor r\rfloor+2$ remains open here.
\end{theorem}

\begin{proposition}\label{prop:edge}
For three-way sparsemax, sample an edge of $\Delta_3$ uniformly and
sample $A$ uniformly along that edge. Then
$\arg\max_i(u_i-A_i)$ has the sparsemax law. In the binary case,
sampling uniformly along $\Delta_2$ and subtracting that point also
works. Binary sparsemax cannot be represented by iid additive noises.
Three-way sparsemax cannot be represented by pairwise-independent
additive noises, even with different marginal laws.
\end{proposition}

\section{A choice probability as a joint CDF}\label{sec:cdf}
Put $x_j=u_0-u_j$ for $1\leq j<N$ and define
$F(x)=p_0(0,-x_1,\ldots,-x_{N-1})$. For a box
$B=\prod_{j=1}^{d}(a_j,b_j]$ in $d$ gap coordinates, write
\begin{equation}\label{eq:rectangle}
  D_B F=\sum_{\omega\in\{0,1\}^{d}}(-1)^{d-|\omega|}F(x^\omega),
  \qquad x^\omega_j=
  \begin{cases}a_j,&\omega_j=0,\\ b_j,&\omega_j=1.\end{cases}
\end{equation}
Here $d=N-1$ unless other gaps are held fixed.

\begin{lemma}\label{lem:cdf}
For $N\geq 2$, an additive representation exists if and only if
$F$ is a joint CDF. If $D_B F=-\delta<0$, then
$\sup_u|Q_0(u)-p_0(u)|\geq\delta/2^d$ for any additive law and
tie rule. This lower bound also applies if $B$ is a box in $d$
gaps and the remaining gaps are fixed strictly above one with the
corresponding alternatives suppressed.
\end{lemma}

\begin{proof}
For an additive law let $G$ be the joint CDF of the differences
$\varepsilon_j-\varepsilon_0$. If each $x_j$ avoids the atoms of its
difference, the anchor's winning event agrees almost surely with the
event defining $G(x)$. Each coordinate has only countably many atoms.
For an exact representation, approach every $x$ from above outside these
atoms. Continuity of $F$ and right continuity of $G$ give $F=G$
everywhere. For an approximate representation, perturb the finitely
many edge levels of the box to avoid all atoms. On the perturbed box,
$D_B G\geq 0$, and the difference between contrasts is bounded by
$2^d\sup_u|Q_0(u)-p_0(u)|$. Let the edge levels tend back to the
original ones. If other gaps are fixed, perturb those levels as well.
The CDF slice is the cumulative function of a subprobability measure
restricted by those upper bounds and still has nonnegative contrasts.

Conversely, suppose $F$ is a CDF. By \eqref{eq:threshold}, $F=0$ if
any $x_j\leq-1$, and $F=1$ if every $x_j\geq 1$. A rival with
$x_j\geq 1$ is inactive because $t\geq u_0-1$, so deleting it has
no effect on the remaining probabilities. The CDF thus gives a law
on $[-1,1]^{N-1}$ with continuous binary entmax marginals. Draw
$(\varepsilon_1,\ldots,\varepsilon_{N-1})$ from this law and set
$\varepsilon_0=0$. The expected maximum
\[
  W(u)=\E\max_i(u_i+\varepsilon_i)
\]
is finite. At every $u$ the anchor can tie another alternative only
on a null event, by the continuous marginals. The derivative of
$W$ in $u_0$ is $p_0(u)$ by bounded convergence of difference
quotients. The same derivative holds for $V_r$ by the
unique-maximizer envelope formula. Holding the other scores fixed,
integrate in $u_0$ to a value where the anchor exceeds every rival
by more than one. There $W(u)=u_0$ and
$V_r(u)=u_0-1/(1+1/r)$, so the constant $W-V_r$ is the same
for all rival scores. Hence $\nabla W=\nabla V_r=p$. The expected
selection vector for any tie rule is a subgradient of $W$ at $u$,
by the pointwise supporting inequality for the maximum. Differentiability
then gives the desired vector. This proof uses compactness only for
the constructed difference law and imposes no density assumption.
\end{proof}

For our positive cases, $F$ is continuous, vanishes at a lower
endpoint of any gap, and reaches one when all gaps are large. It
therefore suffices to prove that its rectangular contrasts are
nonnegative.

\section{Positive representations}\label{sec:positive}
One alternative is trivial. For two alternatives, $F$ is
nondecreasing by monotonicity of $t$ and has the compact endpoints
above. Thus it is a CDF. For the three- and four-alternative cases,
write $v_i=u_i-t$ and for $r>1$ let
$w_i=r\pos{v_i}^{r-1}$ and $S=\sum_i w_i$. Differentiating the
normalization in \eqref{eq:threshold} is valid across support changes
because $s\mapsto\pos{s}^r$ is continuously differentiable and
$S>0$. At a rival gap $x_j$,
\begin{equation}\label{eq:first}
  \frac{\partial v_i}{\partial x_j}=\frac{w_j}{S}-\mathbf 1_{\{i=j\}},
  \qquad \frac{\partial F}{\partial x_j}=\frac{w_0 w_j}{S}.
\end{equation}
When one rival gap increases, that rival's residual is nonincreasing
and all other residuals are nondecreasing. This also follows from
threshold monotonicity and its Lipschitz bound and applies at $r=1$.

\subsection{Three alternatives with \texorpdfstring{$r>1$}{r > 1}}\label{sec:3}
Write $x=x_1$ and $y=x_2$. When all three residuals are positive,
let $g_i=(r-1)/v_i$. Differentiating $F_x=w_0w_1/S$ in $y$ gives
\begin{equation}\label{eq:three}
  F_{xy}=\frac{w_0w_1w_2}{S^2}
         \left(\sum_{i=0}^{2} g_i-\frac{\sum_{i=0}^{2}w_i g_i}{S}\right)
         >0 .
\end{equation}
The weighted mean is at most the largest $g_i$. For fixed $x$,
the residual monotonicities partition the $y$ line into finitely
many intervals with fixed active set. When alternative $0$ or $1$
is inactive, $F_x=0$. When alternative $2$ is inactive, $F_x$ is
independent of $y$ on that interval, by deletion of that rival
from the threshold equation. Continuity of $F_x$ covers their
endpoints and yields monotonicity in $y$. Integrating in $x$
proves the two-gap rectangle inequality.

\subsection{Three-way sparsemax and independence}\label{sec:sparsemax}
At $r=1$, the threshold on a fixed active set $I$ is
$t=(\sum_{i\in I}u_i-1)/|I|$. For $-1<x<1$ this gives, away
from the indicated lines,
\begin{equation}\label{eq:edge}
  \begin{aligned}
    L(x)&=\max(-1-x,\,2x-1),\qquad U(x)=(1+x)/2,\\
    F_x(x,y)&=
    \begin{cases}
      0,& y<L(x),\\
      1/3,& L(x)<y<U(x),\\
      1/2,& y>U(x).
    \end{cases}
  \end{aligned}
\end{equation}
In the middle region all three choices are active. At the
lower transition, the vanishing residual is that of $0$ when
$x<0$ and of $1$ when $x>0$. At the upper transition, rival $2$
drops out. For $x<-1$ the anchor is inactive and for $x>1$ the
first rival is inactive, so $F_x=0$ outside the strip.

Formula \eqref{eq:edge} is the derivative in $x$ of the CDF of
$(X,Y)$ where $X$ is uniform on $[-1,1]$ and, conditional on
$X=x$, $Y$ equals $L(x)$ with probability $2/3$ and $U(x)$
with probability $1/3$. The CDF equals $F$ by integration from
the grounded endpoint, since $F$ is Lipschitz in $x$. Each branch
of $L$ covers half the interval and has mass $1/3$, and the
whole branch of $U$ has mass $1/3$. Conditional on each branch,
the draw is uniform on one edge of the triangle with vertices
$(-1,0)$, $(0,-1)$ and $(1,1)$. These vertices are the images of
the vertices of $\Delta_3$ under
$A\mapsto(A_0-A_1,A_0-A_2)$. This map is affine along the edges.
Lemma~\ref{lem:cdf} now gives the sampler of Proposition~\ref{prop:edge}.
In binary, \eqref{eq:threshold} gives
$F(x)=(1+x)/2$ on $[-1,1]$, with saturation outside. The
difference induced by subtracting $(U,1-U)$ for a uniform
$U$ on $[0,1]$ has this CDF.

For any representation of sparsemax, the anchored CDF argument
can be applied with each alternative as anchor. Deleting all
but the comparison partner in the marginal shows that every
pairwise difference is uniform on $[-1,1]$. Its characteristic
function is $\sin(s)/s$, which is negative at $s=3\pi/2$. For
iid noises the difference characteristic function would be
$|\varphi(s)|^2$. With three pairwise-independent (possibly
non-identical) noises the product of the three characteristic
functions of cyclic differences would be
$|\varphi_0(s)\varphi_1(s)\varphi_2(s)|^2$. It would also be
$(\sin(s)/s)^3$, a contradiction. These arguments use neither
moments nor a joint density for the noises.

\subsection{Two precedents for the sparsemax geometry}\label{sec:geometry}
Figure~2 of Armstrong and Vickers' April 2015 manuscript
\cite{armstrong2015} gives
a singular law for quadratic demand with an outside option and
two nonnegative prices $\pi_1,\pi_2$. Its outside share agrees
with the anchored three-way sparsemax probability on the gaps
$x_j=(3\pi_j-1)/2\geq-1/2$. In particular, the share equals
$(\pi_1+\pi_2)/2$ in the region with both products demanded and
$1/4+3\pi_j/4$ where product $j$ is the sole demanded product.
The outside share saturates at one when both products drop out.
Applying $D_j\mapsto\max(0,(2D_j+1)/3)$ to the triangle differences
$D_j=A_0-A_j$ gives the restricted-price CDF. This transformation
collapses the lower parts of the triangle onto the coordinate
axes, giving their four-segment kite law.

The three-firm quadratic circular-city model of Foros, Kind
and Shaffer \cite[Salop circle demand section]{foros2011} supplies an equivalent
triangle law. Let $X$ be uniform on the unit circle, and take
$\varepsilon_i=-(9/2)d(X,i/3)^2$, where $d$ is shortest
arc distance. At the antipode of firm $i$, the distances
are $1/2$ to $i$ and $1/6$ to each other firm. There the
noise vector equals minus the $i$th unit vector up to a common
shift. Between successive antipodes, each squared distance
is quadratic in an arc coordinate with the same quadratic
coefficient, so their differences are affine. The three
equal-length arcs trace the triangle edges with uniform mass
on each. Their demand analysis assumes full market coverage
and all firms active. The identity in \eqref{eq:edge} gives the
three-way sparsemax law on the full score space, including
scores with inactive alternatives.

\subsection{Four alternatives with \texorpdfstring{$r=2$}{r = 2}}\label{sec:four}
Write $(x,y,z)=(x_1,x_2,x_3)$, $J=\{0,1,2\}$,
$T=\sum_i\pos{v_i}$, and let $k$ be the active count. In an
open region where every member of $J$ is active,
\eqref{eq:first} gives
\begin{equation}\label{eq:fourmixed}
  H:=F_{xy}=\frac{2v_0v_1v_2}{T^2}
            \left(\sum_{i\in J}\frac{1}{v_i}-\frac{k}{T}\right).
\end{equation}
It is zero on open regions lacking a member of $J$. When
all members of $J$ are active, the sum of reciprocals is at
least $9/\sum_{i\in J}v_i\geq 9/T$ by Cauchy--Schwarz. Since
$k\leq4$, this gives $H>0$.

In the all-active region write $a_i=v_i/T$ and let $e_j$ denote
the elementary symmetric polynomial of degree $j$ in the four
$a_i$. A third derivative gives
\begin{equation}\label{eq:fourpoly}
  H_z=\frac{4}{T}\big(e_2-6e_3+24e_4\big).
\end{equation}
For the calculation, put $q=a_3$, $A=\sum_{i\in J}1/v_i$, and
$B=\sum_{i\in J}1/v_i^2$. Then $v_{i,z}=q$ for $i\in J$
and $T_z=4q-1$. Differentiating the bracket in
\eqref{eq:fourmixed} gives $-q B+4T_z/T^2$, and the logarithmic
derivative of its prefactor is $q A-2T_z/T$. Multiplication gives
\eqref{eq:fourpoly} using $\sum_i a_i=1$.
For the sign, $(\sum_i a_i)^2e_2-6(\sum_i a_i)e_3+24e_4$
equals
\begin{equation}\label{eq:squares}
 \begin{aligned}
 &\sum_{i<j}a_i a_j(a_i-a_j)^2
 +\frac12\sum_i a_i^2
      \sum_{\substack{j<l\\ j,l\ne i}}(a_j-a_l)^2\\
 &\hspace{2em}+2\sum_{i<j}a_i^2a_j^2+12a_0a_1a_2a_3 .
 \end{aligned}
\end{equation}
Thus $H$ increases with $z$ in the all-active region. It is
constant in $z$ where alternative $3$ stays inactive and $J$
stays active.

The transitions give the same order. As $z$ increases, members
of $J$ can only enter and alternative $3$ can only exit. On entry
of any member of $J$, $H$ changes from zero to a nonnegative
right limit, including when $3$ exits simultaneously. If all
of $J$ stay active as $3$ exits, $T$ and the residuals are
continuous and $k$ decreases by one. The jump in $H$ is
$2v_0v_1v_2/T^3\geq 0$. The limits in these statements exist
by expanding \eqref{eq:fourmixed} as a polynomial in residuals
divided by powers of $T$. The bound $T\geq 1$ follows from
$\sum_i\pos{v_i}^2=1$ and $0\leq\pos{v_i}\leq1$.

To pass from these slice statements to every box, the support
boundary is null in $(x,y,z)$. Indeed, the equality $v_i=0$
is the graph of the threshold computed without option $i$ as
a function of the other scores for each rival $i$. For the anchor
it is $\sum_{j=1}^3(-x_j)_+^2=1$, which is covered by the
three graphs obtained by solving for any negative $x_j$.
Equation \eqref{eq:first} also shows that
$F_x=2\pos{v_0}\pos{v_1}/T$ is locally Lipschitz because the
threshold is Lipschitz and $T\geq 1$. For almost every $(x,y)$
the boundary is null along the $z$ line. On each such line the
residual monotonicities give finitely many support changes and
the preceding comparisons make $H$ nondecreasing off the
boundary. For almost every fixed $z$ the boundary has null
$(x,y)$ section, and two applications of one-dimensional
integration give
\[
   D_{B_{xy}}F(\cdot,\cdot,z)=\int_{B_{xy}} H(x,y,z)\,\dd x\,\dd y
\]
for every two-gap box $B_{xy}$. Comparing such integrals at
two generic endpoints in $z$ and extending by continuity of
$F$ proves $D_B F\geq 0$ for every three-gap box. This
includes endpoints and slices on the support boundary.
Lemma~\ref{lem:cdf} gives the representation.

\section{Finite obstruction at support entry}\label{sec:negative}
Fix $r\geq 1$, let $m\geq 1$ be the number of rivals, and set
$b=m^{-1/r}$. At baseline the anchor score is zero and each
rival score is $b$, so the anchor has zero residual and the
rival probabilities sum to one. Perturb the rival gaps to
$x_j=-b+\eta d_j$ for small $\eta>0$ with bounded $d$.
The threshold is $O(\eta)$ by its Lipschitz bound and all
rivals stay active. For $r>1$, the mass equation becomes
\begin{equation}\label{eq:linearize}
   1=1-r b^{r-1}\left(\eta\sum_j d_j+mt\right)
          +O(\eta^2)+O(\eta^r).
\end{equation}
The $O(\eta^r)$ term is the anchor's mass. In particular,
\[
  \lim_{\eta\downarrow0}\frac{p_0}{\eta^r}
        =\left(\frac{\sum_j d_j}{m}\right)_+^r .
\]
For $r=1$ the exact local equation is
$mt=(-t)_+-\eta\sum_j d_j$. Its two linear branches give
$p_0/\eta=(\sum_j d_j)_+/(m+1)$.

Give $d_j$ lower endpoint $s/m$ and upper endpoint $s/m+1$.
If a corner has $h$ upper endpoints, $\sum_j d_j=s+h$.
For $f(s)=s_+^r$ and the step-one difference $\Delta$ in
one dimension, the normalized contrast tends to
\begin{equation}\label{eq:limit}
   \lim_{\eta\downarrow0}\frac{D_{B(\eta)}F}{\eta^r}
      =
      \begin{cases}
       m^{-r}\Delta^m f(s), & r>1,\\
       (m+1)^{-1}\Delta^m f(s), & r=1 .
      \end{cases}
\end{equation}
For the obstruction, set $m=\lfloor r\rfloor+2$.
For noninteger $r$ take $s=1$. The falling factorial in
the $m$th derivative of $f$ has exactly one negative factor
on $(0,\infty)$. Integrating that derivative over the
unit $m$-cube, at argument $s$ plus the sum of the cube
coordinates, gives $\Delta^m f(1)<0$. For integer $r$
take $s=-1/2$. The polynomial $s^r$ has zero $m$th
difference. Truncation replaces only the lowest corner value
by zero, changing the difference by
$-(-1)^m(-1/2)^r=-2^{-r}$. A sufficiently small
\emph{finite} $\eta$ therefore gives a strictly negative
contrast $-\delta_r$, and Lemma~\ref{lem:cdf} gives
$c_r=\delta_r/2^m>0$.

In dimensions above $m+1$, fixing the extra gaps strictly
above one already suppresses the extra entmax alternatives,
including after small perturbations of the levels. The same
$m$-gap box then gives the same lower bound by the CDF slice
argument. Equivalently, sending the extra gaps to $+\infty$
removes their constraints from the comparison CDF for every
finite difference vector. The finite comparison also gives the bound for tie selections
that depend on all of the scores.

\subsection{An explicit sparsemax witness}
For $r=1$ and four alternatives take the box with $x_1,x_2$
in $[-1/2,0]$ and $x_3$ in $[-1/2,1]$. For each $x_3$
face, in order of the $(x_1,x_2)$ corners lower--lower,
lower--upper, upper--lower, upper--upper, the anchor
probabilities from \eqref{eq:threshold} are
\[
  (0,0,0,1/8) \quad\text{at }x_3=-1/2,\qquad
  (0,1/6,1/6,1/3) \quad\text{at }x_3=1 .
\]
Subtracting the lower face contrast from the upper gives
$D_B F=-1/8$ and the uniform lower bound $1/64$.

\subsection{An explicit 1.5-entmax witness}
For $r=2$ and five alternatives take every rival gap in $[-3/5,0]$.
At a corner with $h$ upper endpoints, the anchor and $h$ rivals have
score $0$ and the other $4-h$ rivals have score $3/5$. For $h=0$ and
$h=1$ the rivals at $3/5$ alone give the thresholds $1/10$ and
$3/5-3^{-1/2}$. Both are positive, so the anchor is inactive. For
$h=2,3,4$ all five alternatives are active and \eqref{eq:threshold}
reads $125t^2-60t-7=0$, $125t^2-30t-16=0$ and $5t^2=1$, with
negative roots $(6-\sqrt{71})/25$, $(3-\sqrt{89})/25$ and $-5^{-1/2}$.
In order of $h=0,\ldots,4$ the anchor probabilities $\pos{-t}^2$ are
\[
  0,\qquad 0,\qquad \frac{107-12\sqrt{71}}{625},\qquad
  \frac{98-6\sqrt{89}}{625},\qquad \frac15 .
\]
Weighting them by $(-1)^{4-h}\binom4h$ gives
\[
  D_B F=\frac{375+24\sqrt{89}-72\sqrt{71}}{625}
       \approx-8.43\cdot10^{-3},
\]
and Lemma~\ref{lem:cdf} gives the uniform lower bound
$-D_B F/16>5.2\cdot10^{-4}$. The strict inequality follows by
squaring to verify $\sqrt{71}>8.4261$ and $\sqrt{89}<9.434$.

\section{Computational checks}\label{sec:checks}
The proofs apply on the continuous score space. To check
signs, scaling, and boundary conventions, two implementations
generate the control inputs from the stated grids. One
uses threshold bisection and the other uses exact quadratic
active-prefix solves or a bracketed Newton method for the
tested nonquadratic powers. Both use exact rational
arithmetic for the sparsemax interval and softmax controls.
The replay verifies both frozen output hashes. A separate check
reproduces the five-way witness and the positive grid counts.

\begin{table}[htbp]
\caption{Checks of the sampler and sign calculations. For the
asymptotic boxes, discrepancy is relative to the limit in
\eqref{eq:limit}.}\label{tab:checks}
\centering
\begin{tabular}{@{}lp{0.56\linewidth}@{}}
\hline
Check & Outcome\\
\hline
Sparsemax samples & $901$ exact probabilities agree at $306$ score vectors.\\
Four-way sparsemax witness & All eight corners agree and the contrast is $-1/8$.\\
Five-way $1.5$-entmax witness & Corner probabilities agree with the closed forms for all five upper-endpoint counts.
The contrast is approximately $-0.00843$.\\
Positive CDF cases & $2{,}448$ adjacent boxes pass a $10^{-10}$ tolerance.
Of these, $492$ have computed mass above $10^{-40}$ in a high-precision check.
The six grids each have total mass one within $10^{-12}$.\\
Four-way interior polynomial & $455$ normalized compositions of $16$
give positive values, with minimum $3/32$ for the bracket in
\eqref{eq:fourpoly}.\\
Support-entry asymptotics & $40$ boxes across ten exponents and
four scales. At $\eta=2^{-40}$ every contrast is negative and the
maximal relative discrepancy is below $6.1\cdot10^{-4}$.\\
Softmax & Exact positive rectangle masses for two through
seven alternatives.\\
\hline
\end{tabular}
\end{table}

For the first check, one score is zero and the other scores vary
over the $17$ equally spaced points from $-2$ to $2$ in each
coordinate. The winning probability of a choice on a sampled
edge is an interval length obtained by intersecting affine
inequalities. Positive-case grids use gaps from $-1.5$ to $1.5$
by quarters. They cover $N=3$ at $r=5/4,3/2,2,7/2,9/2$ and
$N=4$ at $r=2$. The witness calculation groups corners by the
number of upper endpoints to keep small contrasts numerically
resolvable. Its powers are $1,5/4,3/2,7/4,2,9/4,3,7/2,4,9/2$,
with $\eta=2^{-12},2^{-20},2^{-30},2^{-40}$. The softmax checks
use gaps with $\exp(-x_j)$ set to $2$ at the lower endpoint and
$1/2$ at the upper endpoint. Table~\ref{tab:checks} summarizes the
results.

\section{Scope and implications}\label{sec:scope}
The support of the entmax map depends on the scores. At
$r=2$, this produces a nonnegative boundary contribution in
the four-choice CDF. At five choices a box spanning
support entry has negative contrast. The same obstruction
explains why the family does not inherit the arbitrary-dimension
perturb-and-argmax interpretation of softmax. At sparsemax, the
explicit edge law can be sampled using a discrete edge choice and a
uniform scalar. For example, a three-action decision rule can
reuse that edge draw and scalar to evaluate perturbed hard choices
under two counterfactual score vectors while preserving sparsemax
marginals. For four-way sparsemax, every fixed additive law incurs an
error of at least $1/64$ in the supremum over score vectors for the
anchor probability. In the representable cases,
the anchored CDF identifies the joint law of all relative noises.
The binary marginals, using each alternative as anchor, give continuous
pairwise differences. Thus a shared additive draw fixes the joint choice
law at any finite collection of fixed score vectors. If only the marginal
choice probabilities are prescribed, other couplings are possible.

Direct categorical sampling from evaluated entmax probabilities remains
available in every dimension. The conclusions do not imply speed or
accuracy gains for fitted prediction layers. They classify the exact
additive representation for $1\leq r\leq2$.

For $r>2$, does a representation exist all the way up to
$N=\lfloor r\rfloor+2$? At the symmetric support entry in
Section~\ref{sec:negative}, the limiting forward difference is nonnegative
one order below the obstruction. For $m\leq\lfloor r\rfloor+1$,
the distributional $m$th derivative of $s_+^r$ is a nonnegative
measure. It has a locally integrable power density, or is a positive
atom at zero at order $r+1$ for integer $r$. Averaging this measure
over the unit step intervals gives nonnegative forward differences.
The leading coefficient can vanish. The full question requires
controlling all rectangles, including other support transitions.

\section*{Declarations}
\textbf{Funding.} The authors received no funding for this work.

\textbf{Competing interests.} The authors declare no competing interests
relevant to this article.

\textbf{Author contributions.} All authors contributed equally to this work.

\textbf{Code availability.} The replay is at
\url{https://github.com/sehejjain/additive-entmax}.

\textbf{AI use.} Generative AI tools assisted with literature review,
theorem formulation, proof development and checking, implementation,
numerical verification, manuscript drafting and revision, and private
pre-submission review. The authors assume responsibility for all content.

\bibliographystyle{plainnat}
\bibliography{references}

\end{document}